\pdfoutput=1

\documentclass[letterpaper, 10 pt, conference]{ieeeconf}
\IEEEoverridecommandlockouts
\usepackage{times}
\usepackage{cite}
\usepackage{amsmath,amssymb,booktabs,graphicx}
\usepackage[table]{xcolor}

\definecolor{dgood}{RGB}{24,122,68}
\definecolor{dmuted}{gray}{0.48}
\definecolor{rulegray}{gray}{0.62}
\definecolor{subgray}{gray}{0.42}
\definecolor{rowtint}{gray}{0.94}
\newcommand{\B}[1]{\textbf{#1}}
\newcommand{\ours}{\rowcolor{rowtint}}
\newcommand{\dgoodnum}[1]{\leavevmode{\scriptsize\color{dgood}#1}}
\newcommand{\dlabtight}{\leavevmode{\scriptsize\color{dmuted}\hspace{6pt}$\Delta$}}
\newcolumntype{R}[1]{>{\raggedleft\arraybackslash}p{#1}}
\newcommand{\softdash}[1]{%
  \noalign{\vskip 2.2pt}%
  \multispan{#1}\cleaders\hbox to 4.0pt{\hss{\color{rulegray}\vrule height 0.42pt width 2.1pt}\hss}\hfill\cr
  \noalign{\vskip 2.4pt}}
\newcommand{\subgap}{\addlinespace[3.2pt]}
\newcommand{\meta}[1]{{\color{subgray}#1}}
\newsavebox{\panelAbox}
\newsavebox{\panelBbox}

\makeatletter
\let\NAT@parse\undefined
\makeatother
\usepackage[hidelinks,bookmarks=false]{hyperref}
\hypersetup{
  pdftitle={HeadFreeVLN: Bridging Actuation and Collision Gaps in Panoramic Vision-and-Language Navigation},
  pdfauthor={Mingyang Bi, Weiye Zhu, Runnan Lu, Hao Zheng, Feng Zheng},
  pdfsubject={cs.RO; cs.CV},
  pdfkeywords={Vision-and-Language Navigation, Panoramic Vision, Obstacle Avoidance, Omnidirectional Robots}
}

\title{\LARGE \bf
HeadFreeVLN: Bridging Actuation and Collision Gaps in\\
Panoramic Vision-and-Language Navigation
}

\author{Mingyang Bi$^{1}$, Weiye Zhu$^{1}$, Runnan Lu$^{1}$, Hao Zheng$^{1,2}$, and Feng Zheng$^{1,2,*}$%
\thanks{$^{1}$All authors are with the Southern University of Science and Technology.}%
\thanks{$^{2}$Hao Zheng and Feng Zheng are also with Spatialtemporal AI.}%
\thanks{$^{*}$Corresponding author.}%
}

\begin{document}

\maketitle
\thispagestyle{empty}
\pagestyle{empty}

\begin{abstract}
Panoramic vision-language models achieve strong simulation accuracy in vision-and-language navigation (VLN), yet unexpected mid-path obstacles make real-world deployment unreliable.
Standard training data rarely covers detours around blocked routes, and rotating the chassis in place under actuation noise causes turning drift and wall collisions even on a planned detour.
We present \textsc{HeadFreeVLN}, a panoramic VLN framework for reliable physical obstacle avoidance without architectural changes or retraining from scratch.
We place procedural obstacles along reference routes, synthesize history-consistent detours on existing navigation meshes, and lightly post-train the policy.
At deployment, a virtual heading (VH) interface cyclically shifts $360^\circ$ panoramas to decouple policy heading from chassis yaw for zero-rotation linear motion.
On held-out obstacles, post-training raises collision-free success (CFS) from $39.6\%$ to $60.6\%$, while VH improves CFS by $11.0$ points over body rotation under actuation noise and cuts wall-collision steps by $58\%$ / $56\%$ on noisy R2R-CE and RxR-CE.
Real-world deployment on a four-wheel-steered robot raises CFS from $0\%$ to $80\%$ and cuts body rotation by $97.0\%$.
\end{abstract}

\section{Introduction}
\label{sec:intro}

Vision-and-language navigation in continuous environments (VLN-CE)~\cite{krantz2020vlnce} requires an agent to follow free-form natural-language instructions across complex unseen scenes and stop at the target~\cite{anderson2018r2r,ku2020rxr}.
Recent advances in vision-language models (VLMs) trained via imitation learning in photorealistic simulators~\cite{savva2019habitat} have substantially improved navigation performance.
Based on their visual input modality, existing VLN-CE policies fall into two main categories: single-camera monocular agents~\cite{zhang2024navid,zhang2024uninavid,cheng2024navila,wei2025streamvln,wei2026dualvln,zhou2026leapvln} and multi-view or panoramic agents~\cite{wang2023scalevln,an2023etpnav,gong2026abotn1,wang2026panovln}, with recent approaches adopting $360^\circ$ equirectangular (ERP) panoramas.
By capturing all surrounding views simultaneously, panoramic observations supply richer spatial context and yield markedly higher navigation accuracy.

\begin{figure}[t]
\centering
\includegraphics[width=\columnwidth]{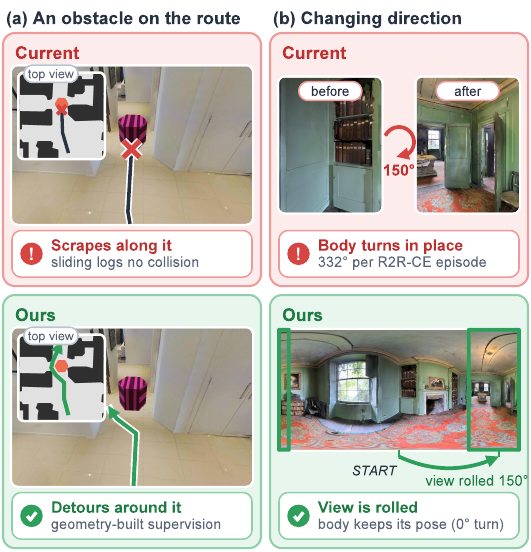}
\caption{Motivation of \textsc{HeadFreeVLN}. (a)~\textbf{Planning layer:} default sliding hides obstacle contact exposed under blocking dynamics; geometry-built detour supervision teaches proactive avoidance of unseen objects. (b)~\textbf{Actuation layer:} body-frame policies rotate the chassis in place, accumulating turning drift and collisions under actuation noise; \emph{virtual heading} rolls the $360^\circ$ panorama instead for $0^\circ$ physical rotation.}
\label{fig:overview}
\end{figure}

Despite strong performance in simulation, deploying panoramic VLN policies on physical robots remains unreliable when unexpected mid-path obstacles block the route.
First, at the planning layer, standard training trajectories follow unobstructed routes while default simulator \emph{sliding} dynamics let agents glide past walls and objects upon contact~\cite{kadian2020sim2real}, masking collisions that drop success rates by $11.7$--$36.1$ points under realistic \emph{blocking} dynamics~\cite{pham2026vlnsafe} (Fig.~\ref{fig:overview}a).
As a result, pretrained policies struggle to proactively detour around unseen mid-path obstacles and resume following the instruction; existing remedies modify discrete graphs~\cite{hong2024obvln}, mask candidate waypoints~\cite{yue2024safevln}, or attach reactive depth guards~\cite{pham2026vlnsafe}, leaving the visual policy itself unable to plan detours around novel obstructions.
Second, planning and execution are tightly coupled during obstacle avoidance.
Even when a policy selects a feasible detour, bypassing a mid-path obstacle demands rapid consecutive heading changes; yet existing panoramic policies still bind every direction change to physical chassis rotation, averaging $332^\circ$ per R2R-CE episode and $666^\circ$ on RxR-CE (Fig.~\ref{fig:overview}b).
Under real wheel actuation noise~\cite{murali2019pyrobot,kadian2020sim2real}, repeated in-place turns accumulate turning drift and overshoot that cause wandering paths and wall collisions in routine navigation and push even a detour-trained policy back into the obstacle.

Our key insight is that reliable obstacle avoidance in panoramic VLN requires jointly addressing detour planning and turn execution in a drop-in manner.
At the planning layer, existing scene navigation meshes already provide the geometric supervision needed to synthesize history-consistent visual detours around newly placed obstacles.
At the execution layer, since yawing an ERP panorama corresponds to a lossless cyclic column shift, $360^\circ$ sensing allows us to decouple \emph{cognitive heading} from \emph{physical chassis yaw} at deployment, enabling the robot to execute planned detours and routine turns without rotating its body in place.

Building on this insight, we present \textsc{HeadFreeVLN}, a panoramic VLN framework for reliable real-world obstacle avoidance that couples geometry-built detour post-training with an actuation-decoupled \emph{virtual heading} (VH) interface.
First, to equip the policy with proactive detouring, we automate history-consistent detour synthesis on existing navigation meshes by placing procedurally varied obstacles along reference routes, planning safety-inflated detours, re-rendering every current and historical panorama, and mixing off-path distractors to prevent unnecessary detours.
Lightweight post-training on this mixed dataset (roughly $7\%$ of the original training data) teaches proactive avoidance of unseen obstacle shapes, colors, and textures while retaining standard navigation accuracy.
Second, at deployment, VH cyclically rolls incoming ERP panoramas to track a virtual orientation; turn actions update only the virtual heading, whereas forward actions move the omnidirectional base linearly along it with zero physical body rotation ($0^\circ$).
Evaluations on standard benchmarks, held-out unseen obstacles under realistic actuation noise, and real-world indoor office deployments confirm the effectiveness of both components without sim-to-real fine-tuning.

The main contributions of this work are threefold:
\begin{itemize}
\item \textbf{Geometry-Built Detour Post-Training.} We propose an automated, history-consistent detour synthesis pipeline on existing navigation meshes, combining procedural obstacles, safety-inflated geometric detours, full-history re-rendering, and off-path distractors to lightly post-train proactive avoidance of unseen obstacles.
\item \textbf{Actuation-Decoupled Virtual Heading.} We introduce a deployment-time cyclic-shift interface for ERP panoramic policies that decouples cognitive orientation from physical chassis yaw without adding parameters or retraining, eliminating physical turning ($332^\circ / 666^\circ \!\to\! 0^\circ$) and preventing turning drift during both obstacle detours and routine navigation.
\item \textbf{Empirical Gains.} On held-out unseen obstacles, \textsc{HeadFreeVLN} raises collision-free success (CFS) from $39.6\%$ to $60.6\%$, while VH improves CFS by $11.0$ points over body rotation under actuation noise; on noisy R2R-CE and RxR-CE, it lifts success rate (SR) by $4.4$ / $3.2$ points and cuts wall-collision steps by $58\%$ / $56\%$. Real-world deployment on an omnidirectional robot further raises CFS from $0\%$ to $80\%$ while reducing cumulative body rotation by $97.0\%$.
\end{itemize}

\section{Related Work}
\label{sec:related}

\subsection{Vision-and-Language Navigation}
\label{sec:rel_vln}
Vision-and-language navigation began with discrete instruction-following benchmarks such as R2R~\cite{anderson2018r2r} and RxR~\cite{ku2020rxr}, before VLN-CE~\cite{krantz2020vlnce} extended the task to continuous control in Habitat~\cite{savva2019habitat}.
Early continuous agents bridged discrete spatial reasoning and low-level control via learned waypoint predictors and topological graph planners~\cite{hong2022cwp,an2023etpnav,wang2023scalevln,ye2025etpr1}.
More recently, VLM-based policies have shifted toward end-to-end continuous navigation by emitting low-level discrete actions as text~\cite{zhang2024navid,zhang2024uninavid,wei2025streamvln,zhou2026leapvln,zhu2027navida,zhang2025activevln}, mid-level locomotion commands~\cite{cheng2024navila}, or metric waypoint trajectories~\cite{wei2026dualvln,zhang2025navfom,zhang2026qwenrobotnav,xue2025omninav}, while multi-view and panoramic observations have substantially raised navigation accuracy~\cite{gong2026abotn1,wang2026panovln}.
Toward practical deployment, recent streaming and runtime frameworks~\cite{wei2025streamvln,wang2026livevln} further reduce online stop-and-go latency via streaming context caching or asynchronous execution.
However, even as visual reasoning and runtime responsiveness mature, existing VLN policies, including $360^\circ$ panoramic navigators, still bind every direction change to physical body yaw and evaluate almost exclusively under noiseless turns, neglecting turning drift captured by hardware-calibrated actuation noise models~\cite{murali2019pyrobot,kadian2020sim2real}.
In contrast, inspired by canonical and equivariant representations in robot learning~\cite{zhang2025canonical,wang2024equidiff}, our deployment-time virtual heading interface exploits the cyclic column symmetry of equirectangular panoramas to decouple cognitive heading from chassis yaw, eliminating physical in-place turns without altering the pretrained action vocabulary.

\subsection{Collision-Aware Navigation}
\label{sec:rel_safe}
Reducing physical collisions in VLN has drawn growing attention.
R2R-UNO~\cite{hong2024obvln} injects obstructions into discrete navigation graphs and trains agents with curriculum learning.
Safe-VLN~\cite{yue2024safevln} applies a simulated 2D occupancy mask to keep predicted waypoints outside obstacle regions.
VLN-Safe~\cite{pham2026vlnsafe} contrasts sliding against blocking contact dynamics and adds a reactive depth guard at execution time.
DualVLN~\cite{wei2026dualvln} trains a fast diffusion local controller on large-scale A$^*$ replanned episodes for dynamic pedestrian avoidance, while VeSTA~\cite{he2026vesta} adds a contact-aware trajectory head and risk critic.
However, these methods either rely on discrete graphs and simulated occupancy masks, intervene reactively with depth near contact, or require dedicated local controllers and large-scale retraining, while still treating physical turn execution as noiseless.
Unlike these approaches, we synthesize safety-inflated geometric detours directly on existing continuous navigation meshes with fully re-rendered observation histories to lightly post-train proactive avoidance of unseen obstacles without depth sensors or extra controllers, and pair this policy at deployment with zero-turn virtual heading execution to prevent turn-induced drift.
\section{Method}
\label{sec:method}

\begin{figure*}[t]
\centering
\vspace*{8pt}
\includegraphics[width=\textwidth]{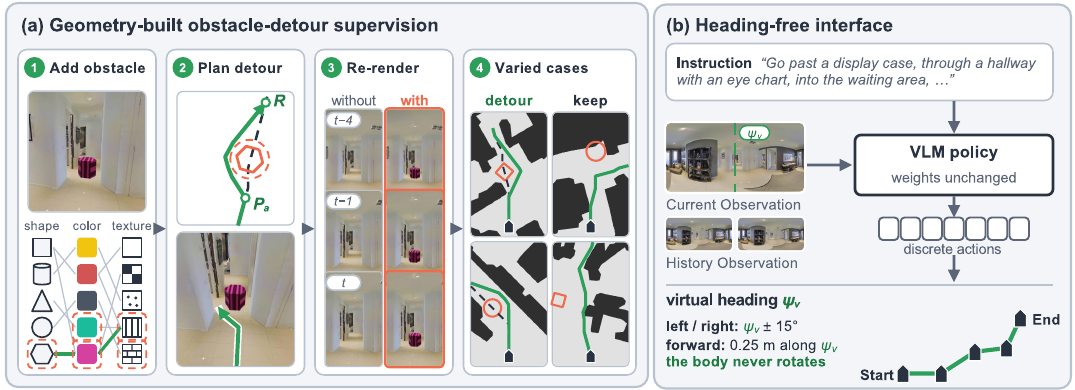}
\caption{Framework of \textsc{HeadFreeVLN}. (a)~\textbf{Geometry-built detour post-training:} procedural obstacles (dashed rings: held-out test appearances) are placed on routes, safety-inflated detours are planned on the navmesh, full observation histories are re-rendered, and off-path distractors keep original labels. (b)~\textbf{Actuation-decoupled virtual heading:} panoramas are cyclically rolled to virtual heading $\psi_{\mathrm{v}}$ via chassis yaw $\hat{\psi}_{\mathrm{b}}$, retaining rolled turn frames in memory and native discrete actions; \textsc{left}/\textsc{right} update only $\psi_{\mathrm{v}}$ while \textsc{forward} moves the base with $0^\circ$ body rotation.}
\label{fig:method}
\end{figure*}

\subsection{Problem Formulation and Framework Overview}
\label{sec:setting}

In panoramic vision-and-language navigation in continuous environments (VLN-CE)~\cite{krantz2020vlnce}, an agent follows a natural-language instruction $I$ across an unseen indoor scene and stops at the goal.
At decision step $t$, a panoramic policy observes an equirectangular (ERP) panorama $o_t \in \mathbb{R}^{H \times W \times 3}$ centered on its heading together with a history $\mathcal{H}_t$ of past panoramas, and predicts body-frame discrete actions from $\mathcal{A} = \{\textsc{forward}\,(0.25\,\mathrm{m}),\ \textsc{left}\,(15^\circ),\ \textsc{right}\,(15^\circ),\ \textsc{stop}\}$.

\textsc{HeadFreeVLN} equips pretrained panoramic VLN policies for reliable physical obstacle avoidance without architectural changes or retraining from scratch.
It operates on any pretrained ERP panoramic policy emitting $\mathcal{A}$ in two coupled stages: first, a geometry-built detour dataset and lightweight post-training stage that equips the policy to plan proactive detours around unseen mid-path obstacles (Section~\ref{sec:obstacle}, Fig.~\ref{fig:method}a); second, an actuation-decoupled virtual heading interface applied at deployment to execute planned detours and routine turns reliably with zero chassis rotation (Section~\ref{sec:vh}, Fig.~\ref{fig:method}b).

\subsection{Geometry-Built Detour Dataset and Post-Training}
\label{sec:obstacle}

To equip panoramic policies with proactive obstacle avoidance, we construct a history-consistent visual detour dataset directly from existing scene navigation meshes (Fig.~\ref{fig:method}a) and lightly post-train the pretrained policy on it.

\paragraph{Procedural obstacle placement and mesh re-planning}
For a training state along reference path $P$, we insert a procedurally generated rigid obstacle with circumscribed radius $0.30$--$0.40\,\mathrm{m}$ and height $0.5$--$1.2\,\mathrm{m}$, randomly composed across diverse shapes, colors, and textures, onto $P$ at $1.1$--$2.4\,\mathrm{m}$ ahead of the agent.
We rebuild the Habitat navigation mesh with the obstacle inflated by a $0.15\,\mathrm{m}$ safety margin beyond the $0.10\,\mathrm{m}$ agent radius and plan the shortest collision-free detour polyline $P'$ rejoining $P$.
A blocking placement is accepted only if (i)~the obstacle center is initially navigable, (ii)~the detour adds $0.05$--$1.0\,\mathrm{m}$ over $P$, (iii)~the obstacle lies at least $0.5\,\mathrm{m}$ from path corners, (iv)~the rejoin point is navigable, and (v)~re-planning on the unperturbed mesh reproduces the original trajectory direction.

\paragraph{History-consistent re-rendering}
At every accepted state, we re-render \emph{all} panoramas fed to the policy, both the current view and every historical frame in $\mathcal{H}_t$, with the obstacle present in the scene, ensuring temporal consistency between observation memory and the current view.

\paragraph{Off-path distractors}
To prevent unnecessary detours around non-blocking clutter, we additionally synthesize \emph{off-path distractor} samples satisfying $d_{\mathrm{clear}} > r_{\mathrm{obs}} + 0.4\,\mathrm{m}$, where $d_{\mathrm{clear}}$ is the lateral clearance between the obstacle and the reference path and $r_{\mathrm{obs}}$ is the obstacle radius.
Since such objects leave sufficient clearance and do not obstruct traversal, these samples retain the unmodified original trajectory as training labels, teaching the policy to distinguish blocking obstacles from non-blocking clutter.

\begin{table*}[t]
\centering
\vspace*{8pt}
\caption{Comparison on noiseless R2R-CE and RxR-CE val-unseen. ``--'' not reported; Obs.: monocular (\textsf{S.RGB}) vs.\ panoramic (\textsf{Pano.}); Rot.: commanded body rotation; $^{*}$our reproduction; \textsc{HeadFreeVLN} uses detour post-training with VH.}
\label{tab:lit}
\footnotesize
\setlength{\tabcolsep}{3.8pt}
\begin{tabular}{llcrrrrrcrrrrr}
\toprule
 & & & \multicolumn{5}{c}{R2R-CE val-unseen} & & \multicolumn{5}{c}{RxR-CE val-unseen} \\
\cmidrule(lr){4-8}\cmidrule(lr){10-14}
Method & Venue & Obs. & NE$\downarrow$ & OS$\uparrow$ & SR$\uparrow$ & SPL$\uparrow$ & Rot.$\downarrow$ & & NE$\downarrow$ & SR$\uparrow$ & SPL$\uparrow$ & nDTW$\uparrow$ & Rot.$\downarrow$ \\
\midrule
NaVid~\cite{zhang2024navid}          & RSS'24   & \textsf{S.RGB} & 5.47 & 49.1 & 37.4 & 35.9 & -- & & -- & -- & -- & -- & -- \\
NaVILA~\cite{cheng2024navila}        & RSS'25   & \textsf{S.RGB} & 5.22 & 62.5 & 54.0 & 49.0 & -- & & 6.77 & 49.3 & 44.0 & 58.8 & -- \\
StreamVLN~\cite{wei2025streamvln}    & ICRA'26  & \textsf{S.RGB} & 4.90 & 63.6 & 56.4 & 50.2 & -- & & 5.65 & 54.4 & 45.4 & 63.7 & -- \\
LeaP-VLN~\cite{zhou2026leapvln}      & arXiv'26 & \textsf{S.RGB} & 3.71 & 73.9 & 67.5 & 59.1 & -- & & 3.89 & 69.6 & 52.8 & -- & -- \\
\midrule
ScaleVLN~\cite{wang2023scalevln}     & ICCV'23  & \textsf{Pano.} & 4.80 & --   & 55.0 & 51.0 & -- & & -- & -- & -- & -- & -- \\
ETPNav~\cite{an2023etpnav}           & TPAMI'25 & \textsf{Pano.} & 4.71 & 65.0 & 57.0 & 49.0 & -- & & 5.64 & 54.8 & 44.9 & 61.9 & -- \\
PanoVLN$^{*}$~\cite{wang2026panovln} & arXiv'26 & \textsf{Pano.} & 2.75 & 82.4 & 76.7 & 70.7 & $332^\circ$ & & 2.84 & 76.3 & 65.9 & 72.8 & $666^\circ$ \\
\ours
\textsc{HeadFreeVLN} (Ours)          & Ours     & \textsf{Pano.} & 2.80 & 81.5 & 75.9 & 69.6 & $0^\circ$ & & 2.90 & 75.9 & 65.9 & 71.9 & $0^\circ$ \\
\bottomrule
\end{tabular}
\end{table*}

\paragraph{Dataset composition and evaluation splits}
Obstacles are randomly composed from $11$ shapes, $12$ colors, and $4$ surface textures.
To test appearance generalization, $3$ shapes (hexagonal prism, capsule, L-shaped prism), $3$ colors (teal, orange, magenta), and $2$ textures (stripes, brick) are excluded from training and reserved strictly for evaluation.
Across $60$ Matterport3D training scenes spanning $3{,}675$ episodes ($30.6\%$ R2R and $69.4\%$ RxR), $3{,}968$ placements yield $18{,}851$ training obstacle samples: $10{,}800$ blocking samples, of which $8{,}374$ induce at least $30^\circ$ initial deviation, plus $8{,}051$ off-path distractors.
These obstacle samples replace $19.6\%$ of a $96{,}000$-sample mixed post-training dataset, amounting to roughly $7\%$ of the original training data.
On R2R-CE val-unseen, we build two evaluation splits: \textbf{T1 (blocking)} with $573$ episodes placing unseen-shape and unseen-color obstacles on the path, half with unseen textures, and \textbf{T2 (off-path)} with $401$ episodes placing non-blocking distractors beside the path.

\paragraph{Discrete detour conversion and lightweight post-training}
For each blocking sample, we convert the geometric detour polyline $P'$ into a discrete action target sequence matching the policy's prediction horizon via a pure-pursuit tracker with a $0.45\,\mathrm{m}$ look-ahead, turning $15^\circ$ when heading error exceeds $7.5^\circ$ and advancing $0.25\,\mathrm{m}$ otherwise.
Using the mixed $96{,}000$-sample dataset, we perform lightweight continuation post-training of the pretrained panoramic policy while keeping its network architecture and discrete action vocabulary unchanged.

\subsection{Actuation-Decoupled Virtual Heading}
\label{sec:vh}

Even when the detour-trained policy plans a safe path around an obstacle, executing rapid consecutive turns through physical chassis rotation amplifies turning drift under real actuation noise.
To eliminate turn-induced drift at deployment without adding parameters or retraining, let $\psi_{\mathrm{b}}$ denote the physical yaw of the robot chassis and $\hat{\psi}_{\mathrm{b}}$ its onboard inertial measurement unit (IMU) estimate.
Since a camera rotation by $\delta$ around the vertical axis corresponds to a lossless cyclic shift of an ERP image by $\delta W / 2\pi$ columns, we decouple the policy's \emph{cognitive heading} $\psi_{\mathrm{v}}$ from the physical chassis yaw $\psi_{\mathrm{b}}$ (Fig.~\ref{fig:method}b).
At each step, the policy receives the panorama it would observe if facing $\psi_{\mathrm{v}}$:
\begin{equation}
  \tilde{o}_t = \mathrm{Roll}\!\left(o_t,\ \Big\lfloor \tfrac{W}{2\pi}\,\mathrm{wrap}(\psi_{\mathrm{v}} - \hat{\psi}_{\mathrm{b}}) \Big\rceil \right),
  \label{eq:roll}
\end{equation}
where $\mathrm{Roll}(\cdot, n)$ shifts image columns cyclically by $n$ pixels and $\mathrm{wrap}(\cdot)$ maps angles to $(-\pi, \pi]$.
Since the integer column shift is recomputed from $\psi_{\mathrm{v}} - \hat{\psi}_{\mathrm{b}}$ on the raw panorama at each step rather than accumulated across steps, discretization error remains bounded within half a pixel ($\pm 180^\circ / W$, i.e., $\pm 0.14^\circ$ at $W = 1280$) with no cumulative drift.

Action execution is mapped cleanly into the physical base frame:
\begin{itemize}
\item \textsc{left} and \textsc{right} update only the virtual heading ($\psi_{\mathrm{v}} \leftarrow \psi_{\mathrm{v}} \pm 15^\circ$, respectively) with \emph{zero physical chassis rotation} ($\Delta \psi_{\mathrm{phys}} = 0$).
\item \textsc{forward} moves the omnidirectional base $0.25\,\mathrm{m}$ along $\psi_{\mathrm{v}}$ (i.e., along bearing $\psi_{\mathrm{v}} - \hat{\psi}_{\mathrm{b}}$ in the body frame) while keeping the physical chassis orientation fixed.
\end{itemize}
Setting $\psi_{\mathrm{b}} = \psi_{\mathrm{v}}$ after every update recovers standard body-rotating execution as a special case for which~(\ref{eq:roll}) is the identity.
Crucially, as physical wheels never perform in-place rotations, turn-induced lateral scrub and angular overshoot~\cite{murali2019pyrobot,kadian2020sim2real} are eliminated at their source; wheel actuation perturbations occur only during linear motion steps.
At deployment, VH retains the policy's native discrete action vocabulary unchanged and appends each rolled panorama $\tilde{o}_t$ to $\mathcal{H}_t$, preserving the visual history structure expected by the pretrained panoramic policy while removing physical chassis turning.

\section{Experiments}
\label{sec:experiments}

\subsection{Experimental Setup}
\label{sec:setup}

\paragraph{Benchmarks, policy backbone, and actuation noise}
We evaluate on the R2R-CE and RxR-CE val-unseen splits, instantiating \textsc{HeadFreeVLN} (abbreviated \texttt{HFVLN} in compact tables and Fig.~\ref{fig:real_qual}) on the released \texttt{PanoVLN} checkpoint~\cite{wang2026panovln}, which pairs a VLM with a frozen panoramic geometry encoder~\cite{guo2026panovggt} over $W = 1280$ ERP panoramas using its native multi-step action-chunking rollout.
To model physical actuation, we reproduce Habitat's hardware-calibrated \texttt{PyRobot} LoCoBot ILQR noise~\cite{murali2019pyrobot,kadian2020sim2real} using deterministic step-indexed draws keyed by $(\text{seed}, \text{episode}, t)$ at $\times 0.5$ and $\times 1.0$ noise scales so both execution modes share identical base noise.
Every physical \textsc{forward} step injects identical longitudinal, lateral, and yaw perturbations into both execution modes, whereas physical \textsc{left}/\textsc{right} turns incur turning drift and lateral scrub only in the body-rotating execution mode.
Under VH, virtual turns incur no actuation noise; to ensure a fair evaluation without oracle simulator pose, VH does not access ground-truth yaw $\psi_{\mathrm{b}}$ in~(\ref{eq:roll}), and instead uses a simulated IMU estimate $\hat{\psi}_{\mathrm{b}}$ corrupted by realistic gyro drift ($0.03^\circ/\sqrt{\text{step}}$ angular random walk).

\paragraph{Post-training protocol and obstacle dynamics}
We post-train on the $96{,}000$-sample mixed dataset constructed in Section~\ref{sec:obstacle} for $750$ optimizer steps.
To isolate the contribution of detour supervision from continuation training, we also evaluate a matched control (\texttt{PanoVLN + Clean Post-Train}) trained on the exact same $96{,}000$ indices and schedule with the original obstacle-free expert samples restored at the $18{,}851$ obstacle positions.
On the T1 and T2 obstacle splits (Section~\ref{sec:obstacle}), we follow~\cite{pham2026vlnsafe} and evaluate both \emph{sliding} (allowing surface glide upon contact) and \emph{blocking} (rejecting and logging obstacle-contacting moves) dynamics under the same simulator evaluation protocol.

\paragraph{Metrics}
We report navigation error (NE), oracle success (OS), SR, success weighted by path length (SPL), normalized dynamic time warping (nDTW), cumulative physical rotation (Rot.), and total collision steps per episode (Coll.\ Steps).
On obstacle suites, our primary metric is \emph{collision-free success} (CFS: success with zero obstacle contact under blocking dynamics), alongside blocking SR, sliding SR, obstacle-contact episode share (Obs.\ Coll.; Coll.\ in Table~\ref{tab:obst}), and mean hit attempts (Hits).

\begin{table}[t]
\centering
\vspace*{8pt}
\caption{Obstacle-avoidance evaluation on (a)~held-out blocking obstacles (T1, $573$ eps, evaluated with VH) and (b)~off-path distractors (T2, $401$ eps, sliding). Best per column in bold.}
\label{tab:obst}
\footnotesize
\setlength{\tabcolsep}{2.4pt}
\begin{tabular}{@{}lrrrrr@{}}
\toprule
\multicolumn{6}{@{}l}{\textit{(a) Held-out blocking obstacles (T1, $573$ eps)}} \\
Method & CFS$\uparrow$ & SR$\uparrow$ & Coll.$\downarrow$ & Hits$\downarrow$ & SR (sld)$\uparrow$ \\
\midrule
PanoVLN (Pretrained)       & 39.6 & 60.2 & 37.5 & 4.83 & 72.1 \\
PanoVLN + Guard~\cite{pham2026vlnsafe} & 36.6 & 60.2 & 38.9 & \textbf{1.86} & 71.6 \\
PanoVLN + Clean Post-Train & 39.6 & 62.1 & 36.5 & 5.03 & 71.7 \\
\textbf{HFVLN (Ours)}      & \textbf{60.6} & \textbf{72.9} & \textbf{17.3} & 2.02 & \textbf{75.9} \\
\midrule
\multicolumn{6}{@{}l}{\textit{(b) Off-path distractor specificity on HFVLN (T2, $401$ eps, sliding)}} \\
\multicolumn{3}{@{}l}{Scene Condition} & Coll.$\downarrow$ & SR (sld)$\uparrow$ & Path Ratio \\
\midrule
\multicolumn{3}{@{}l}{Clean routes} & -- & 75.6 & -- \\
\multicolumn{3}{@{}l}{With off-path distractors} & $2.7\%$ & \textbf{78.1} & $1.04$ \\
\bottomrule
\end{tabular}
\end{table}

\begin{table*}[t]
\centering
\vspace*{8pt}
\caption{Body-rotating vs.\ virtual-heading (VH) execution without and with LoCoBot actuation noise~\cite{murali2019pyrobot,kadian2020sim2real}. Bold: better mode under noise; dashed rules split noiseless from noisy regimes. $\Delta$: VH $-$ Body-Rot.\ under noise, computed before rounding. (a)~Blocking dynamics, \textsc{HeadFreeVLN} policy; (b)~sliding, pretrained PanoVLN.}
\label{tab:noise}
\footnotesize
\setlength{\tabcolsep}{4.05pt}
\sbox{\panelAbox}{%
\begin{tabular}{p{24pt}p{44pt}R{34pt}R{44pt}R{46pt}p{20pt}R{34pt}R{36pt}R{40pt}R{44.38pt}}
\toprule
\multicolumn{2}{l}{\textit{(a) T1} \meta{($n = 573$)}} & \multicolumn{3}{c}{Safety} & & \multicolumn{4}{c}{Navigation} \\
\cmidrule(lr){3-5}\cmidrule(lr){7-10}
Noise & Execution & CFS$\uparrow$ & Obs.\ Coll.$\downarrow$ & Coll.\ Steps$\downarrow$ & & SR$\uparrow$ & SPL$\uparrow$ & nDTW$\uparrow$ & Path (m)$\downarrow$ \\
\midrule
None & Body-Rot. & 63.70 & 15.53 & 4.01 & & 74.35 & 65.48 & 71.29 & 12.44 \\
\ours & VH (Ours) & 60.56 & 17.28 & 4.68 & & 72.95 & 64.13 & 69.32 & 12.87 \\
\softdash{10}
$\times 0.5$ & Body-Rot. & 48.52 & 31.06 & 9.63 & & 72.95 & 59.15 & 62.59 & 14.61 \\
\ours & VH (Ours) & \B{59.51} & \B{21.29} & \B{4.34} & & \B{75.57} & \B{65.63} & \B{71.48} & \B{12.59} \\[-0.5pt]
      & \dlabtight & \dgoodnum{+10.99} & \dgoodnum{$-$9.77} & \dgoodnum{$-$5.29} & & \dgoodnum{+2.62} & \dgoodnum{+6.48} & \dgoodnum{+8.89} & \dgoodnum{$-$2.02} \\
\subgap
$\times 1.0$ & Body-Rot. & 35.95 & 44.15 & 13.61 & & 67.54 & 46.91 & 56.59 & 18.71 \\
\ours & VH (Ours) & \B{46.95} & \B{32.46} & \B{5.97} & & \B{70.68} & \B{58.46} & \B{67.95} & \B{13.91} \\[-0.5pt]
      & \dlabtight & \dgoodnum{+10.99} & \dgoodnum{$-$11.69} & \dgoodnum{$-$7.65} & & \dgoodnum{+3.14} & \dgoodnum{+11.55} & \dgoodnum{+11.36} & \dgoodnum{$-$4.80} \\
\midrule
\end{tabular}}
\sbox{\panelBbox}{%
\begin{tabular}{p{24pt}p{44pt}rrrrrcrrrrr}
\multicolumn{2}{l}{\textit{(b) Val-Unseen}} & \multicolumn{5}{c}{R2R-CE \meta{($n = 1{,}839$)}} & & \multicolumn{5}{c}{RxR-CE \meta{($n = 3{,}669$)}} \\
\cmidrule(lr){3-7}\cmidrule(lr){9-13}
Noise & Execution & SR$\uparrow$ & SPL$\uparrow$ & nDTW$\uparrow$ & Coll.\ Steps$\downarrow$ & Path (m)$\downarrow$ & & SR$\uparrow$ & SPL$\uparrow$ & nDTW$\uparrow$ & Coll.\ Steps$\downarrow$ & Path (m)$\downarrow$ \\
\midrule
None & Body-Rot. & 76.73 & 70.74 & 75.87 & 1.66 & 10.41 & & 76.26 & 65.94 & 72.82 & 5.94 & 17.79 \\
\ours & VH (Ours) & 77.71 & 71.50 & 76.32 & 1.52 & 10.44 & & 76.42 & 65.91 & 72.78 & 5.72 & 17.89 \\
\softdash{13}
$\times 1.0$ & Body-Rot. & 72.54 & 55.14 & 65.27 & 7.66 & 13.97 & & 71.44 & 48.98 & 59.16 & 19.92 & 25.78 \\
\ours & VH (Ours) & \B{76.94} & \B{67.27} & \B{74.22} & \B{3.22} & \B{11.57} & & \B{74.60} & \B{60.88} & \B{70.34} & \B{8.80} & \B{19.51} \\[-0.5pt]
      & \dlabtight & \dgoodnum{+4.40} & \dgoodnum{+12.13} & \dgoodnum{+8.95} & \dgoodnum{$-$4.44} & \dgoodnum{$-$2.39} & & \dgoodnum{+3.16} & \dgoodnum{+11.90} & \dgoodnum{+11.18} & \dgoodnum{$-$11.11} & \dgoodnum{$-$6.27} \\
\bottomrule
\end{tabular}}
\usebox{\panelAbox}\\[1pt]\usebox{\panelBbox}
\end{table*}

\subsection{Main Results}
\label{sec:main_results}

\paragraph{Standard obstacle-free benchmarks}
Table~\ref{tab:lit} shows that \textsc{HeadFreeVLN} preserves standard obstacle-free navigation capability while reducing commanded chassis rotation from $332^\circ$ on R2R-CE and $666^\circ$ on RxR-CE to $0^\circ$.
Across both benchmarks, our method closely matches pretrained \texttt{PanoVLN} in NE, OS, SPL, and nDTW, achieving $75.9\%$ SR on both R2R-CE and RxR-CE.

\paragraph{Unseen obstacle detouring}
Table~\ref{tab:obst}(a) demonstrates that geometry-built detour post-training enables proactive avoidance of completely unseen obstacle shapes, colors, and textures on T1.
Without detour supervision, pretrained \texttt{PanoVLN} achieves only $39.6\%$ CFS and collides with the obstacle on $37.5\%$ of episodes, averaging $4.83$ hit attempts per episode.
With geometry-built detour post-training, \textsc{HeadFreeVLN} raises CFS to $60.6\%$, lifts blocking SR from $60.2\%$ to $72.9\%$, reduces obstacle-contact episodes from $37.5\%$ to $17.3\%$, and lowers mean hit attempts from $4.83$ to $2.02$.
In contrast to this large improvement under blocking dynamics, default sliding SR rises modestly from $72.1\%$ to $75.9\%$, confirming that sliding masks severe physical contact.

\paragraph{Actuation-noise robustness and planning--execution synergy}
Table~\ref{tab:noise}(a) shows why detour planning must be paired with actuation-decoupled execution under realistic wheel noise.
On T1, executing the same detour-trained policy with physical body rotation destabilizes tight detour turns: CFS drops from $63.70\%$ without noise to $48.52\%$ at $\times 0.5$ noise and collapses to $35.95\%$ at $\times 1.0$, while obstacle-contact episodes surge to $44.15\%$.
Executing the identical policy with VH retains $59.51\%$ CFS at $\times 0.5$ and reaches $46.95\%$ vs.\ $35.95\%$ CFS at $\times 1.0$, cutting obstacle-contact episodes by $11.69$ points, total collision steps from $13.61$ to $5.97$, and path length by $4.80\,\mathrm{m}$ while boosting SPL by $+11.55$.

Table~\ref{tab:noise}(b) evaluates VH directly on pretrained \texttt{PanoVLN} to isolate execution gains from detour post-training, showing that the same benefit extends to obstacle-free navigation.
Under LoCoBot $\times 1.0$ noise on R2R-CE, body-rotating execution suffers severe path wandering and wall collisions while SPL falls to $55.14$; eliminating physical turns with VH improves SR by $+4.40$ to $76.94\%$, raises SPL by $+12.13$ and nDTW by $+8.95$, cuts wall-collision steps by $58\%$ from $7.66$ to $3.22$, and saves $2.39\,\mathrm{m}$ of path length.
On turn-heavier RxR-CE, VH lowers collision steps by $56\%$ from $19.92$ to $8.80$, trims $6.27\,\mathrm{m}$ of excess path length, and lifts SR by $+3.16$, SPL by $+11.90$, and nDTW by $+11.18$.

\subsection{Ablation Study}
\label{sec:ablation}

\paragraph{Effectiveness of detour supervision}
Table~\ref{tab:obst}(a) isolates the impact of geometry-built detour supervision against two controls on T1.
First, \texttt{PanoVLN + Clean Post-Train} stays flat at $39.6\%$ CFS with $36.5\%$ obstacle contact and $5.03$ hit attempts, proving that the $+21.0$-point CFS gain of \textsc{HeadFreeVLN} comes from synthesized detour supervision rather than continuation training alone.
Second, attaching the reactive simulator-depth guard \texttt{Guard}~\cite{pham2026vlnsafe} to pretrained \texttt{PanoVLN} vetoes imminent forward collisions and reduces repeat hit attempts from $4.83$ to $1.86$, yet cannot guide the robot around the blocking object and lowers CFS to $36.6\%$ with $38.9\%$ obstacle contact.
By proactively planning visual detours from RGB panoramas alone, \textsc{HeadFreeVLN} outperforms depth-assisted \texttt{PanoVLN + Guard} by $+24.0$ points in CFS and $+12.7$ points in blocking SR.

\paragraph{Off-path distractor specificity}
Table~\ref{tab:obst}(b) evaluates \textsc{HeadFreeVLN} on the $401$ T2 episodes comparing \emph{Clean routes} without placed obstacles against \emph{With off-path distractors} placing non-blocking objects beside the path.
With distractors present, \textsc{HeadFreeVLN} maintains $78.1\%$ versus $75.6\%$ sliding SR with a mean path-length ratio of $1.04$ and only $2.7\%$ obstacle contact, showing that \textsc{HeadFreeVLN} avoids unnecessary detours around non-blocking clutter without degrading accuracy.

\paragraph{Virtual heading decision fidelity under noiseless execution}
Comparing the noiseless rows in Table~\ref{tab:noise} verifies that cyclic ERP view shifting does not disrupt policy decision-making.
Without actuation noise, VH closely matches body-rotating execution in both navigation success and trajectory similarity, achieving $76.32$ vs.\ $75.87$ nDTW on R2R-CE and $72.78$ vs.\ $72.82$ nDTW on RxR-CE with nearly identical SR, SPL, and path length.
On noiseless T1, both execution modes likewise achieve comparable detour quality, with $72.95\%$ vs.\ $74.35\%$ SR and $69.32$ vs.\ $71.29$ nDTW, confirming that VH preserves the pretrained policy's path fidelity while delivering large robustness gains once physical wheel noise is present.

\subsection{Real-World Deployment}
\label{sec:real_world}

\paragraph{Hardware setup}
We deploy \textsc{HeadFreeVLN} on a four-wheel independent steering (4WIS) omnidirectional mobile platform equipped with an onboard Jetson Orin NX running ROS~2 for sensing, control, and communication.
A six-camera RGB rig mounted on the chassis stitches surround views online into $1280\times 640$ equirectangular panoramas without using depth inputs, while policy inference runs synchronously on a local RTX~5090 workstation (${\sim}1.0\,\mathrm{s}$ per query).
We evaluate \texttt{PanoVLN} and \textsc{HeadFreeVLN} directly on the robot without sim-to-real fine-tuning.

\begin{table}[t]
\centering
\caption{Real-world evaluation on Scenario~2 (facing away from the goal with a mid-path obstacle; $5$ trials per method).}
\label{tab:real_world}
\footnotesize
\setlength{\tabcolsep}{3.0pt}
\begin{tabular}{@{}lccccc@{}}
\toprule
Method & SR$\uparrow$ & CFS$\uparrow$ & \begin{tabular}[c]{@{}c@{}}Body\\Rot.\ ($^\circ$)$\downarrow$\end{tabular} & \begin{tabular}[c]{@{}c@{}}Turn\\Time (s)$\downarrow$\end{tabular} & \begin{tabular}[c]{@{}c@{}}Time$^\dagger$\\(s)$\downarrow$\end{tabular} \\
\midrule
PanoVLN & 60\% & 0\% & $186.3 \pm 30.6$ & $10.3 \pm 2.1$ & $79.0 \pm 1.2$ \\
\textbf{HFVLN (Ours)} & \textbf{80\%} & \textbf{80\%} & $\mathbf{5.6 \pm 0.5}$ & $\mathbf{0.0}$ & $\mathbf{70.6 \pm 2.1}$ \\
\bottomrule
\end{tabular}
\vspace{2pt}
\begin{minipage}{\linewidth}
\scriptsize
\emph{Notes:} \emph{Body Rot.} is IMU-measured cumulative yaw change ($\sum |\Delta\psi|$); \emph{Turn Time} sums commanded turning intervals excluding panorama-capture and VLM-inference pauses ($0.0$\,s under VH, where the $5.6^\circ$ residual reflects passive drift over 6--7\,m of linear motion).
$^\dagger$End-to-end completion time (incl.\ VLM inference and 4WIS wheel-steering reorientation) averaged over successful trials.
\end{minipage}
\end{table}

\begin{figure*}[t]
\centering
\vspace*{8pt}
\includegraphics[width=\textwidth]{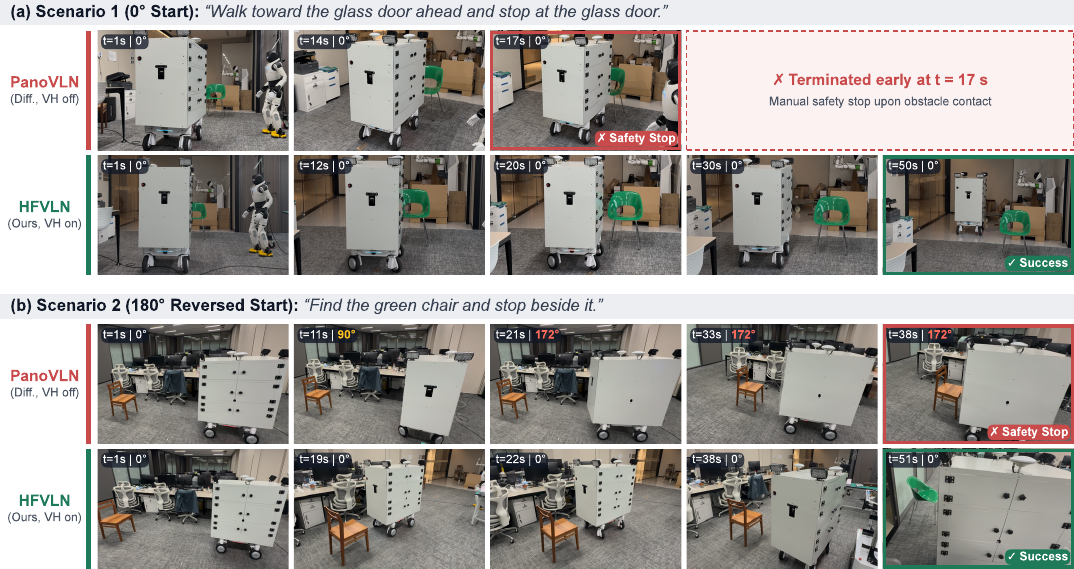}
\caption{Real-world deployment comparing \texttt{PanoVLN} (differential-style body-rotating baseline, \textsf{Diff.}) and \textsc{HeadFreeVLN} (\texttt{HFVLN}) across two office scenarios. (a)~\textbf{Scenario~1 (facing the goal):} \texttt{PanoVLN} contacts the green chair and triggers a safety stop ($t = 17\,\mathrm{s}$); \texttt{HFVLN} detours at $0^\circ$ body yaw to the glass door ($t = 50\,\mathrm{s}$). (b)~\textbf{Scenario~2 (facing away from the goal):} \texttt{PanoVLN} rotates in place (${\sim}20\,\mathrm{s}$, reaching $172^\circ$ yaw) and contacts the wooden chair, triggering a safety stop ($t = 38\,\mathrm{s}$); \texttt{HFVLN} sidesteps directly without body rotation to the green chair ($t = 51\,\mathrm{s}$). Badges ($t\,|\,\theta$) report elapsed time and IMU-measured chassis yaw $\theta$; \emph{Safety Stop} marks manual intervention upon obstacle contact.}
\label{fig:real_qual}
\end{figure*}

\paragraph{Qualitative results}
Fig.~\ref{fig:real_qual} compares both policies across two office scenarios with mid-path chair obstacles: Scenario~1 starts facing the target glass door, whereas Scenario~2 starts facing $180^\circ$ away from the target green chair.
In both scenarios, \texttt{PanoVLN} fails to detour around the blocking chair and collides with it, triggering a manual safety stop upon contact at $t = 17\,\mathrm{s}$ in Scenario~1 and, after spending ${\sim}20\,\mathrm{s}$ rotating in place to $172^\circ$ chassis yaw, at $t = 38\,\mathrm{s}$ in Scenario~2.
By contrast, \textsc{HeadFreeVLN} holds $0^\circ$ chassis yaw and smoothly detours around each obstacle to reach the goal at $t = 50\,\mathrm{s}$ and $t = 51\,\mathrm{s}$, respectively. Full rollouts are provided in the accompanying supplementary video.

\paragraph{Quantitative results}
Since Scenario~2 simultaneously tests large-angle reorientation and mid-path obstacle avoidance, we conduct five repeated trials per method on this scenario (Table~\ref{tab:real_world}), counting any obstacle contact or manual safety stop as a collision failure and safety stops also as unsuccessful.
\textsc{HeadFreeVLN} achieves $80\%$ SR and $80\%$ CFS, substantially outperforming \texttt{PanoVLN} at $60\%$ SR and $0\%$ CFS, whose goal-reaching runs all graze the wooden chair en route.
By eliminating $10.3\,\mathrm{s}$ of commanded turning time, VH reduces IMU-measured cumulative chassis rotation by $97.0\%$, from $186.3^\circ$ down to $5.6^\circ$ of passive drift, and shortens successful episode completion time by $10.7\%$, from $79.0\,\mathrm{s}$ to $70.6\,\mathrm{s}$ including VLM inference.
Overall, these trials confirm that combining detour post-training with virtual heading substantially improves navigation safety and reliability in real-world deployment.

\section{Discussion}
\label{sec:discussion}

Our detour post-training and evaluation focus on static indoor obstacles, combining large-scale simulation benchmarks with physical validation in two office scenarios; extending the framework to dynamic obstacles (e.g., moving pedestrians) and broader multi-building deployments remains natural future work.
In addition, to preserve drop-in compatibility with pretrained panoramic VLN policies, our current implementation retains discrete step-wise actions and synchronous VLM inference (${\sim}1.0\,\mathrm{s}$ per query on hardware); coupling virtual heading with continuous local trajectory controllers or asynchronous, lightweight inference would further support higher-speed motion in dynamic environments.

\section{Conclusion}
\label{sec:conclusion}

We presented \textsc{HeadFreeVLN}, a panoramic VLN framework for reliable obstacle-avoiding deployment on physical robots without modifying policy architectures or retraining from scratch.
Lightweight post-training on geometry-built, history-consistent detour data raises unseen-obstacle collision-free success from $39.6\%$ to $60.6\%$ while preserving standard benchmark accuracy.
At deployment, actuation-decoupled virtual heading eliminates all commanded chassis turns, reducing cumulative rotation from $332^\circ$ on R2R-CE and $666^\circ$ on RxR-CE to $0^\circ$, improves CFS by $11.0$ points over body-rotating execution during noisy obstacle detouring, and cuts wall-collision steps by $58\%$ on noisy R2R-CE and $56\%$ on noisy RxR-CE.
Real-world 4WIS trials further confirm zero-shot sim-to-real transfer, raising CFS from $0\%$ to $80\%$ while reducing cumulative body rotation by $97.0\%$ and completion time by $10.7\%$, showing that pairing proactive detour planning with zero-turn execution enables safer, more reliable omnidirectional navigation.

\AtBeginEnvironment{thebibliography}{\interlinepenalty=10000}
\bibliographystyle{IEEEtran}
\bibliography{refs}

\end{document}